\newif\ifanonymous
\anonymousfalse
\newif\ifralfinal
\ifanonymous\ralfinalfalse\else\ralfinaltrue\fi
\ifralfinal
  \documentclass[letterpaper, 10 pt, journal, twoside]{IEEEtran}
\else
  \documentclass[letterpaper, 10 pt, conference]{ieeeconf}
  \IEEEoverridecommandlockouts
  \providecommand{\IEEEPARstart}[2]{#1#2}

\fi

\usepackage[T1]{fontenc}
\usepackage{cite}
\usepackage{amsmath,amssymb,amsfonts,amsthm}
\usepackage{graphicx}
\usepackage{booktabs}
\usepackage{multirow}
\usepackage{array}
\usepackage[table]{xcolor}
\usepackage{tabularx}
\usepackage{etoolbox}
\usepackage{url}
\usepackage{pifont}
\makeatletter\providecommand\captionof[1]{\def\@captype{#1}\caption}\makeatother % same as capt-of
\usepackage[hidelinks]{hyperref}

\graphicspath{{figures/}}

\newcommand{\tr}{\operatorname{tr}}

\newtheorem{proposition}{Proposition}
\definecolor{wspgreen}{HTML}{1B7F5A}
\definecolor{gradred}{HTML}{C8553D}
\definecolor{astra}{HTML}{6C4FD8}
\definecolor{inkblue}{HTML}{285B7A}
\newcommand{\papertitle}{\fontsize{16.5}{21}\selectfont\sffamily\bfseries {\color{gradred}Learn}, Then {\color{wspgreen}Edit}: LLM-Agent Weight-Space Programming\\ for Continual VLA Learning}
\newcommand{\titlelogo}{\IfFileExists{figures/logo.png}{\raisebox{-0.30\height}{\includegraphics[height=1.55em]{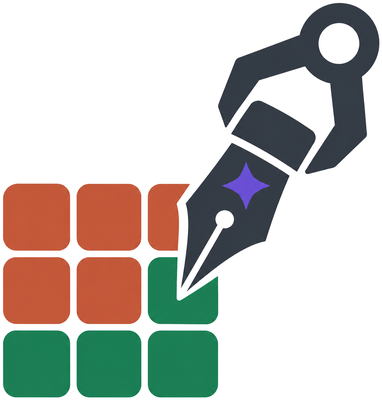}}\hspace{0.35em}}{}}
\newcommand{\projecturl}{https://lzrbit.github.io/ALTER/}
\newcommand{\ghicon}{\raisebox{-0.12em}{\includegraphics[height=0.9em]{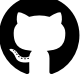}}}% GitHub glyph (Font Awesome Free, CC BY 4.0)
\newcommand{\globeicon}{\raisebox{-0.12em}{\includegraphics[height=0.9em]{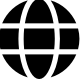}}}% globe glyph, same source
\newcommand{\hficon}{\raisebox{-0.12em}{\includegraphics[height=0.95em]{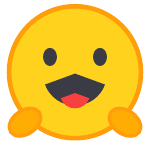}}}% Hugging Face face
\newcommand{\linkline}{{\small\ghicon~\href{https://github.com/lzrbit/ALTER}{GitHub}\qquad
  \hficon~\href{https://huggingface.co/datasets/lzrbit/ALTER}{Hugging Face}\qquad
  \globeicon~\href{\projecturl}{Website}}}
\definecolor{headfill}{HTML}{E3F1EB}
\definecolor{groupfill}{HTML}{F1F2F4}
\newcommand{\yes}{{\color{wspgreen}\ding{51}}}
\newcommand{\no}{{\color{gradred}\ding{55}}}
\newcommand{\nap}{{\color{black!40}--}}
\newcommand{\headrow}{}

\newcommand{\grouprowfill}[2]{\rowcolor{groupfill}\multicolumn{#1}{@{}l}{\rule{0pt}{2.0ex}\textit{#2}}\\}

\let\origthebibliography\thebibliography\ifralfinal\renewcommand{\thebibliography}[1]{\origthebibliography{#1}\setlength{\itemsep}{0.9pt}}\else\renewcommand{\thebibliography}[1]{\origthebibliography{#1}\setlength{\itemsep}{0.9pt}\setlength{\parsep}{0pt}}\fi
\ifralfinal\else\fi
\newcommand{\principlewidth}{\ifralfinal\columnwidth\else0.95\columnwidth\fi}
\newcommand{\casestudywidth}{\columnwidth}
\begin{document}
\bstctlcite{IEEEexample:BSTcontrol}

\ifralfinal
\title{\titlelogo\papertitle}
\author{Zirui Li$^{1}$, Zhiqi Mao$^{1}$, Dongming Wu$^{2}$, Qihang Huang$^{1}$, Yangang Ren$^{1}$, Boyu Ma$^{1}$, Ziwei Liu$^{3}$, and Chen Lv$^{1}$\\[3pt]
\linkline%
\thanks{This work was supported by the Nanyang Technological University (NTU) AI-for-X Postdoctoral Fellowship of the National Research Foundation (NRF) under Grant 026374-00006. \textit{(Corresponding authors: Ziwei Liu; Chen Lv.)}}%
\thanks{$^{1}$Zirui Li, Zhiqi Mao, Qihang Huang, Yangang Ren, Boyu Ma, and Chen Lv are with the School of Mechanical and Aerospace Engineering, Nanyang Technological University, Singapore 639798.}%
\thanks{$^{2}$Dongming Wu is with MMLab, The Chinese University of Hong Kong, Hong Kong SAR, China.}%
\thanks{$^{3}$Ziwei Liu is with S-Lab, College of Computing and Data Science, Nanyang Technological University, Singapore 637335.}%
}
\markboth{}{Li \MakeLowercase{\textit{et al.}}: Learn, Then Edit}
\else
\title{\LARGE \bf \titlelogo\papertitle}
\author{Author Names Omitted for Anonymous Review}
\fi

% Page-1 teaser across both columns, placed under the title block.
\makeatletter
\let\@oldmaketitle\@maketitle
\renewcommand{\@maketitle}{\@oldmaketitle
  \begin{center}
  % \vspace{-4pt}
  \includegraphics[width=\textwidth]{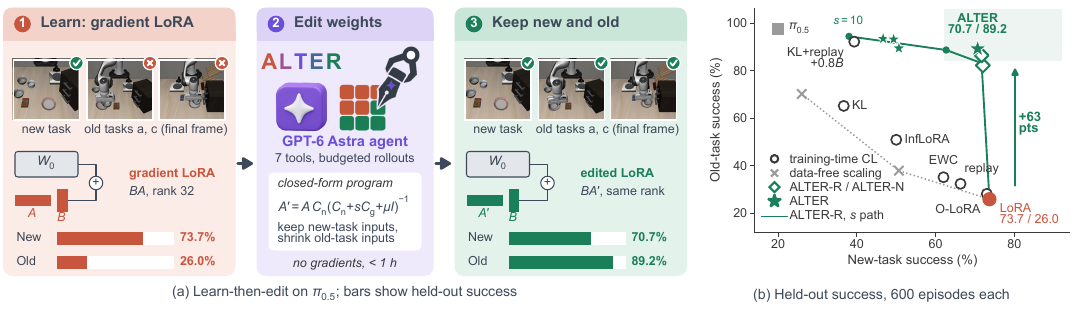}
  \setcounter{figure}{0}% IEEEtran typesets the title block more than once
  \captionof{figure}{Learn-then-edit. (a)~Gradient LoRA learns a new task but erases old skills; an LLM agent edits the LoRA weights with a closed-form program, without gradients, and restores them. Bars: held-out success. (b)~Held-out success on ss0 over 600 episodes per method; green line: ALTER-R over $s$.}
  \label{fig:teaser}
  \end{center}
  \vspace{-6pt}}
\makeatother
\maketitle
\ifralfinal\else\thispagestyle{empty}\pagestyle{empty}\fi

\begin{abstract}
Vision-language-action (VLA) policies must keep acquiring skills after deployment, but fine-tuning them on a new task can erase the skills they already have. We present, to the best of our knowledge, the first study of \emph{weight-space programming} (WSP) for continual learning of VLA manipulation policies, in which a language-model agent reads and edits network weights directly. In our \emph{learn-then-edit} method, ALTER (Agent-Led Tuning-free Editing for Robots), gradient-based LoRA fine-tuning learns the new task; an LLM agent, GPT-6 Astra, then writes a short, gradient-free program that keeps the low-rank update active on new-task inputs and suppresses it on old-task inputs, using seven tools and a fixed budget of closed-loop practice rollouts. On $\pi_{0.5}$ with LIBERO-PRO tasks that swap the objects of a known instruction, LoRA raises new-task success from 20.0\% to 73.7\% but lowers old-task success from 97.5\% to 26.0\%. In four independent agent sessions of under one hour each, editing \textbf{cuts this forgetting by 88--94\%}. Fixed editing programs retain 30--58 points more old-task success than EWC-, O-LoRA- and InfLoRA-style training at comparable new-task success, and the effect holds across tasks, seeds and a two-task sequence.
\end{abstract}

\section{Introduction}
\label{sec:intro}

\IEEEPARstart{V}{ision}-language-action (VLA) models such as $\pi_0$ and $\pi_{0.5}$~\cite{black2024pi0,pi2025pi05} build generalist manipulation policies on large vision-language backbones. Once deployed, such policies encounter tasks outside their training distribution and must be updated~\cite{li2026continualdrive,li2026failpointx,ren2026improving}, typically by fine-tuning low-rank adapters (LoRA)~\cite{hu2022lora} on a few demonstrations. Fine-tuning acquires the new task but can overwrite existing skills, a phenomenon known as catastrophic forgetting~\cite{kirkpatrick2017overcoming}, and the effect is most severe when the new task conflicts with an old one. Fig.~\ref{fig:setup} shows LIBERO-PRO~\cite{zhou2025liberopro} tasks that keep an instruction but swap the object positions. On such a task, LoRA fine-tuning of $\pi_{0.5}$ raises new-task success from 20.0\% to 73.7\%, while average success on four old tasks falls from 97.5\% to 26.0\%, as Fig.~\ref{fig:teaser}b shows; on the old task that shares the instruction, it falls from 100\% to 8--10\%.

Continual learning methods typically counter forgetting during training, by penalizing changes to important parameters~\cite{kirkpatrick2017overcoming}, replaying old data~\cite{rolnick2019experience}, or restricting the update to directions unused by old inputs~\cite{wang2023orthogonal,liang2024inflora}. Under task conflict, these constraints trade one task for the other. Table~\ref{tab:main} shows this trade-off for the training-time methods we evaluated: those that exceed 60\% new-task success retain at most 34\% old-task success, whereas those that retain most old skills learn substantially less. Table~\ref{tab:tiers} further shows that the losses concentrate on the old tasks that share the new task's motion, which training-time constraints protect least.

\emph{Weight-space programming} (WSP)~\cite{takehi2026sparks} offers an alternative: a language-model agent reads and edits the weights of a trained network directly, treating them as a program rather than leaving them entirely to an optimizer. Existing WSP studies on robot policies, including $\pi_{0.5}$, repair one task at a time~\cite{zhang2026can,abbas2026distilling,coelho2026sparks}, and those that address retention consider language models or small networks~\cite{li2026weightcode,skianis2026weightspace}. As Table~\ref{tab:approaches} summarizes, no prior work to our knowledge lets an LLM agent edit the weights of a VLA policy so that it retains old tasks after learning a new one.

\begin{figure*}[t]
\centering
\includegraphics[width=\textwidth]{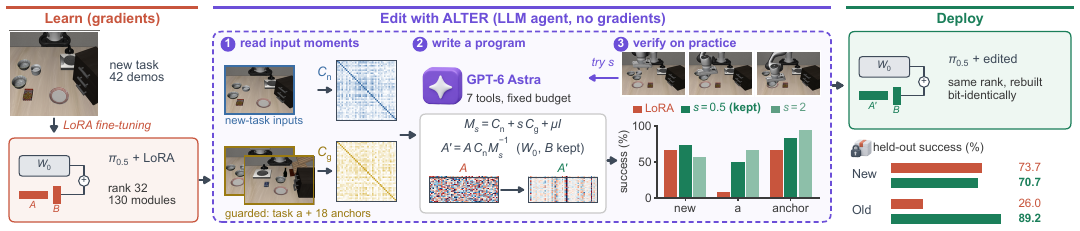}
\caption{Overview. Gradient LoRA learns the new task; in a budgeted session, marked by the dashed box, an LLM agent reads layer statistics, writes a program that edits $A$, and verifies it on practice rollouts. Real data from one layer and one session.}
\label{fig:method}
\end{figure*}

Our premise is that forgetting need not be prevented during learning, because much of it can be undone afterwards: whether a low-rank update harms an old task depends on the inputs to which it responds, and these are characterized by activation statistics. We therefore propose ALTER (\emph{Agent-Led Tuning-free Editing for Robots}), a \emph{learn-then-edit} method, shown in Fig.~\ref{fig:method}, in which gradient-based LoRA fine-tuning provides plasticity and weight-space programming provides stability. After LoRA learns a new task, an LLM agent receives the frozen base weights, the LoRA factors and the per-layer second moments of inputs from the new task and from a few guarded old tasks. Using seven tools and a fixed budget of simulated practice rollouts, it writes a short program that edits the update without gradients, tests it and submits it. Each submission is re-executed and verified bit for bit, and the held-out evaluation is never visible to the agent.

Every submitted program is a closed-form ridge map that preserves the response of the update on new-task inputs and attenuates it on old-task inputs, as illustrated in Fig.~\ref{fig:principle}. We show that this map minimizes a covariance-weighted least-squares objective, preserves the LoRA rank and the factor $B$ without loss of optimality, and traces a monotone learning--retention path in its single strength parameter. The operator itself is named in the task brief, and a simple strength rule performs about as well as the agent. Section~\ref{sec:sessions} shows that the agent's contribution is a working, verified instantiation obtained within an hour.

The contributions of this letter are as follows.
\begin{itemize}
\item To the best of our knowledge, the first study of weight-space programming for task-incremental continual learning of a VLA manipulation policy, together with an agent interface that separates practice feedback from held-out evaluation and makes every submitted edit reproducible.
\item An analysis of the resulting programs: a closed-form, rank-preserving edit with a monotone strength path~\cite{jin2023dataless,salami2025lorm,meng2023mass,fang2025alphaedit}, and an ill-conditioning of the flow-time MLP that determines whether the edit succeeds.
\item A closed-loop evaluation on $\pi_{0.5}$ with 600 held-out episodes per method and paired intervals. Editing reduces LoRA's forgetting by 88--94\% in all four agent sessions; fixed programs exceed EWC-, O-LoRA- and InfLoRA-style training by 30--58 points of old-task success; and the effect transfers across tasks, seeds, held-out sets and a task sequence. A case study traces one session step by step.
\end{itemize}

\begin{table}[t]
\centering
\caption{Comparison of approaches to retaining old skills.}
\label{tab:approaches}
\scriptsize
\setlength{\tabcolsep}{3pt}
\begin{tabularx}{\columnwidth}{@{}>{\raggedright\arraybackslash}Xccccc@{}}
\toprule
\headrow Approach & No grad. & Data & Post hoc & Agent & VLA CL \\
\midrule
EWC~\cite{kirkpatrick2017overcoming}, Replay~\cite{rolnick2019experience} & \no & \yes & \no & \no & \no \\
O-LoRA~\cite{wang2023orthogonal}, InfLoRA~\cite{liang2024inflora} & \no & \yes & \no & \no & \no \\
CLARE~\cite{romer2026clare} & \no & \yes & \no & \no & \yes \\
RETAIN~\cite{yadav2025retain} & \yes & \no & \yes & \no & \yes \\
ReWeave~\cite{xu2026reweave} & \yes & \nap & \nap & \yes & \yes \\
AlphaEdit~\cite{fang2025alphaedit}, LoRM~\cite{salami2025lorm}, TCR~\cite{chen2026tcr} & \yes & \yes & \yes & \no & \no \\
WSP repair~\cite{zhang2026can,abbas2026distilling,coelho2026sparks} & \yes & \yes & \yes & \yes & \no \\
WeightCode~\cite{li2026weightcode}, WSP-ICL~\cite{skianis2026weightspace} & \yes & \yes & \nap & \yes & \no \\
\rowcolor{headfill}\textbf{ALTER (ours)} & \yes & \yes & \yes & \yes & \yes \\
\bottomrule
\end{tabularx}
\vspace{2pt}

\raggedright\scriptsize
\nap: not applicable. No grad.: no gradient training for retention; Data: uses task data or statistics; Post hoc: edits an already trained update; Agent: an LLM agent writes the edit; VLA CL: evaluated on continual learning of VLAs.
\end{table}

\section{Related Work}
\label{sec:related}

\textbf{Continual learning for robot policies.}
LIBERO~\cite{liu2023libero} established benchmarks for lifelong manipulation. General continual learning methods constrain training through parameter importance~\cite{kirkpatrick2017overcoming}, rehearsal~\cite{rolnick2019experience} or orthogonal low-rank subspaces~\cite{wang2023orthogonal,liang2024inflora}. For VLA policies, recent methods add and route adapters without stored exemplars~\cite{romer2026clare}, interpolate between pretrained and fine-tuned weights~\cite{yadav2025retain}, or merge experts and residual policies in weight space~\cite{park2026carve,zhu2026resmerge}. Pretrained VLAs forget less than policies trained from scratch, and modest replay is often sufficient~\cite{liu2026pretrained}. In our conflict setting, however, Table~\ref{tab:main} shows that 20\% replay retains only 31\% old-task success, which motivates restoring old behavior after training.

\textbf{Closed-form weight editing and merging.}
Knowledge editing inserts associations in closed form while preserving outputs on retained keys~\cite{meng2023mass,fang2025alphaedit}, and regression-based merging combines models so that each layer reproduces its sources on their inputs~\cite{jin2023dataless}. The same covariance-weighted least-squares form has been used to recalibrate LoRA units~\cite{he2026loda}, to merge LoRA task vectors recursively~\cite{gao2026jome}, to merge LoRA modules that share $B$~\cite{salami2025lorm}, and to merge $\pi_{0.5}$ specialists by ridge regression on rollout activations~\cite{chen2026tcr}; our map is the two-model case of the last two. We therefore do not propose a new operator. Our contributions are its use for VLA continual learning, an analysis, given in Section~\ref{sec:programs}, of why it fails on a flow-matching policy unless the flow-time MLP is treated separately, and an agent that instantiates and tunes it from closed-loop feedback.

\textbf{Weight-space programming and LLM agents.}
WSP~\cite{takehi2026sparks} treats network weights as a program that an LLM can read and write, with or without tools. Subsequent work installs new capabilities into small networks~\cite{li2026weightcode}, writes two tasks in sequence into small language models and observes forgetting~\cite{skianis2026weightspace}, and lets a text-only agent edit its own weights~\cite{fan2026selfupgrading}. For robot policies, recent and concurrent studies edit $\pi_{0.5}$ to repair instruction grounding~\cite{zhang2026can}, to distill an instruction with a MEMIT-style ridge update~\cite{abbas2026distilling} or to correct recurring failures~\cite{coelho2026sparks}, each on a single task. ReWeave~\cite{xu2026reweave} adds LIBERO-PRO tasks to a frozen $\pi_{0.5}$ through an agent-edited harness, agentic architectures orchestrate and evolve driving stacks at the system level~\cite{huang2026rosedrive,huang2026agentmot}, and FWSP~\cite{yao2026fwsp} replaces the LLM with deterministic forward-only operators. None of these studies uses an agent to edit VLA weights so that old tasks are retained after a new one is learned.

\section{Learn, Then Edit}
\label{sec:method}

\subsection{Problem setting}
\label{sec:setting}
Let $\pi_{W_0}$ denote a pretrained VLA policy and $\mathcal{T}_\mathrm{new}$ a new task with a few demonstrations. LoRA fine-tuning adds an update $\Delta W_S = BA$ to each adapted linear module, with $B\in\mathbb{R}^{d_\mathrm{out}\times r}$ and $A\in\mathbb{R}^{r\times d_\mathrm{in}}$, trained with the policy's own loss; we denote the trained update by $S$ and omit the module index where unambiguous. Old tasks are either \emph{guarded}, with a few practice demonstrations available during editing, or \emph{hidden} and never observed; Section~\ref{sec:exp_setup} lists both sets. The goal is an edited factor $A'$ such that $BA'$ retains $\mathcal{T}_\mathrm{new}$ and restores the old tasks without further gradient training.

A single teacher-forced forward pass of $\pi_{W_0}$ yields, for every module, the second moments of its inputs on held-apart new-task demonstrations and on guarded-task demonstrations, $C_\mathrm{n} = \mathbb{E}_\mathrm{new}[xx^\top]$ and $C_\mathrm{g} = \mathbb{E}_\mathrm{guard}[xx^\top]$. These matrices, the base weights and the LoRA factors are the only inputs available to an edit.

\subsection{Agent interface}
\label{sec:agent}
The edit is written by an off-the-shelf coding agent, which we call the ALTER agent: the Codex CLI with GPT-6 Astra at high reasoning effort. Its built-in shell, file, web and sub-agent tools are disabled, and it interacts with the policy only through seven tools served over the Model Context Protocol and executed by a logging gateway. \texttt{kernel\_exec} runs Python in a CPU-only sandbox with read-only access to the base weights, the LoRA factors, the input statistics of all 130 adapted modules and the reference outcomes of $\pi_{W_0}$ and $S$; \texttt{probe} returns teacher-forced loss changes on fixed frames; \texttt{rollout} evaluates a candidate in closed loop on up to 60 practice episodes; the remaining tools handle notes, budget queries and submission.

A \emph{session} is one agent run from the task brief to a submission. It is limited to 200 practice episodes, 15 probes, 150 kernel runs, 120 tool calls and 4~h. Practice episodes come from the new task, the guarded tier~a and 18 guarded anchor tasks described in Section~\ref{sec:exp_setup}; held-out layouts, seeds and hidden tasks are inaccessible. Edits must be closed-form, that is, built from decompositions, projections, least squares and ridge regression with a single linear solve, so candidates can only be compared through budgeted probes and rollouts. The brief asks the agent to maximize practice retention above a supplied trade-off curve while keeping the practice learning gain above 23.3 points, and it names an input-side ridge solution among the permitted operations; the agent decides how to instantiate it and how strong to make it. On submission, the program is re-executed in a fresh sandbox and accepted only if the rebuilt adapter is bit-identical to the tested one. All sessions were audited against these rules before any held-out evaluation.

\subsection{The weight programs}
\label{sec:programs}
\begin{figure}[t]
\centering
\includegraphics[width=\principlewidth]{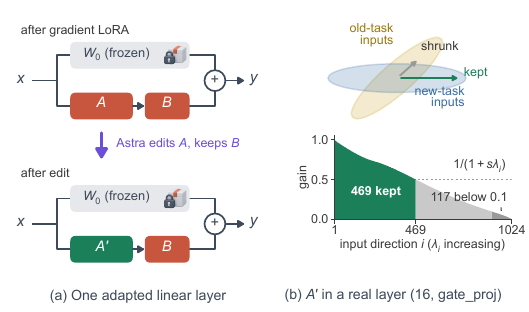}
\caption{Principle of the edit. (a)~Only $A$ is edited. (b)~Input moments and per-direction gain of one layer ($s=0.5$).}
\label{fig:principle}
\end{figure}

All four reported sessions submitted the same class of program: a closed-form ridge map applied to the factor $A$ of every module, illustrated in Fig.~\ref{fig:principle}. For one module, consider
\begin{equation}
\begin{split}
J_s(\Delta W') = {}& \mathbb{E}_\mathrm{new}\|(\Delta W'-\Delta W_S)x\|^2 \\
&+ s\,\mathbb{E}_\mathrm{guard}\|\Delta W'x\|^2 + \mu\|\Delta W'\|_F^2 ,
\end{split}
\label{eq:objective}
\end{equation}
where the first term preserves the response of the update on new-task inputs, the second suppresses it on guarded inputs, $s>0$ controls the trade-off and $\mu>0$ is a small ridge term.

\begin{proposition}\label{prop:ridge}
Let $M_s = C_\mathrm{n} + sC_\mathrm{g} + \mu I$. Then $J_s$ has the unique minimizer
\begin{equation}
\Delta W^\star = \Delta W_S\, C_\mathrm{n} M_s^{-1} = B\,A', \qquad A' = A\, C_\mathrm{n} M_s^{-1}.
\label{eq:solution}
\end{equation}
\end{proposition}
\begin{proof}
$J_s$ is a strictly convex quadratic; setting its gradient $2[(\Delta W'-\Delta W_S)C_\mathrm{n} + s\Delta W'C_\mathrm{g} + \mu\Delta W']$ to zero gives $\Delta W' M_s = \Delta W_S C_\mathrm{n}$. Substituting $\Delta W_S = BA$ completes the proof.
\end{proof}

Consequently, editing only $A$ incurs no loss of optimality, as the shared-$B$ merge of~\cite{salami2025lorm} also implies: the optimum over all dense matrices is itself a rank-$r$ LoRA with the same $B$ and is deployed exactly like $S$. In the generalized eigenbasis of $(C_\mathrm{g}, C_\mathrm{n}+\mu I)$, the edit scales the $s{=}0$ ridge fit of the update, which approximates $\Delta W_S$ for small $\mu$, by $1/(1+s\lambda_i)$ along direction $i$, where $\lambda_i$ is the ratio of guarded-input energy to new-task energy plus $\mu$ in that direction. Directions dominated by old-task inputs are therefore suppressed and those dominated by new-task inputs are retained, which amounts to a soft null space computed once for all $s$. Because this basis is not orthogonal, the response shrinks while $A'$ itself may grow in directions where both $C_\mathrm{n}$ and $C_\mathrm{g}$ are small, an effect examined in Section~\ref{sec:ablation}. Fig.~\ref{fig:principle}b shows the gains on a real layer, the gate projection of action-expert layer~16 at $s=0.5$: the gain exceeds 0.5 in 469 of the 1024 input directions and falls below 0.1 in 117, so the edit keeps most of the update and suppresses a smaller set of directions dominated by guarded inputs.

\begin{proposition}\label{prop:monotone}
Let $T_\mathrm{g}(s) = \mathbb{E}_\mathrm{guard}\|\Delta W^\star_s x\|^2$ and $T_\mathrm{n}(s) = \mathbb{E}_\mathrm{new}\|(\Delta W^\star_s - \Delta W_S)x\|^2 + \mu\|\Delta W^\star_s\|_F^2$. For $s_1 < s_2$, $T_\mathrm{g}(s_1)\ge T_\mathrm{g}(s_2)$ and $T_\mathrm{n}(s_1)\le T_\mathrm{n}(s_2)$.
\end{proposition}
\begin{proof}
Optimality gives $T_\mathrm{n}(s_1)+s_1T_\mathrm{g}(s_1)\le T_\mathrm{n}(s_2)+s_1T_\mathrm{g}(s_2)$ and $T_\mathrm{n}(s_2)+s_2T_\mathrm{g}(s_2)\le T_\mathrm{n}(s_1)+s_2T_\mathrm{g}(s_1)$. Adding them yields $(s_1-s_2)(T_\mathrm{g}(s_1)-T_\mathrm{g}(s_2))\le 0$, and the first inequality then gives the second claim.
\end{proof}

Selecting $s$ thus reduces to a one-dimensional search along a monotone trade-off, which the agent performs with practice rollouts. Eq.~\eqref{eq:solution} coincides with several known estimators: (i)~the regression merge of $(W_0+\Delta W_S, C_\mathrm{n})$ with $(W_0, sC_\mathrm{g})$~\cite{jin2023dataless}; (ii)~the covariance-regularized least squares of MEMIT~\cite{meng2023mass} with the gradient update as the target; and (iii)~the two-model case of shared-$B$ LoRA merging~\cite{salami2025lorm} and of prior-centered ridge merging~\cite{chen2026tcr}. AlphaEdit~\cite{fang2025alphaedit} instead projects onto the null space of $C_\mathrm{g}$ and refits. Computationally, the map requires one $d_\mathrm{in}\times d_\mathrm{in}$ linear solve per module; after a single generalized eigendecomposition per module, the edit for any $s$ follows in closed form, so a 121-strength trade-off path for all 130 modules is obtained in three minutes on a CPU, before any rollout.

\textbf{The flow-time MLP.}
In $\pi_{0.5}$, the action expert is conditioned on the flow-matching time through a two-layer MLP whose inputs are sinusoidal embeddings of a scalar. The new-task statistics of this MLP have rank at most 264 in 1024 dimensions, so with a small $\mu$ the map in~\eqref{eq:solution} amplifies weak directions by several orders of magnitude; at inference, flow times outside the sampled span then cause the edited MLP to diverge. Either a larger $\mu$ or excluding the time MLP from the ridge map avoids this failure. All four sessions excluded it, as required by the brief: three projected it onto the guard null space and one reset it to zero. The post hoc ablation in Section~\ref{sec:ablation} explains why this matters.

\subsection{Task sequences}
\label{sec:sequence}
For the $k$-th task, a new LoRA is trained on top of the base policy and all previously edited adapters, second moments are recorded on the current policy, and the guarded set is extended with the demonstrations of earlier tasks. The same program then edits the new LoRA, and the deployed policy concatenates the edited adapters along the rank dimension, so the rank grows by $r$ per task.

\section{Experiments}
\label{sec:experiments}

\subsection{Setup}
\label{sec:exp_setup}

\begin{figure}[t]
\centering
\includegraphics[width=\columnwidth]{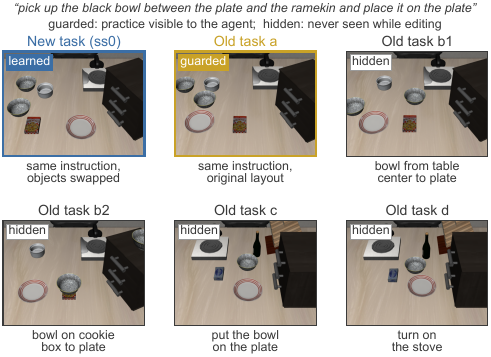}
\caption{Evaluation tasks. Old task~a is guarded, with practice demonstrations visible to the agent; b1--d are hidden.}
\label{fig:setup}
\end{figure}

\textbf{Policy and tasks.} The base policy is the public $\pi_{0.5}$ checkpoint fine-tuned on LIBERO~\cite{pi2025pi05,liu2023libero}. It has 3.6B parameters and an 18-layer action expert of width 1024 that outputs 50-step action chunks with 10 flow-matching steps at 20\,Hz. The main new task, \emph{ss0} in Fig.~\ref{fig:setup}, is spatial-swap task~0 of LIBERO-PRO~\cite{zhou2025liberopro}, which shares the instruction of LIBERO-Spatial task~0 but swaps the objects; the base policy succeeds in 20.0\% of its episodes. Old tasks are grouped into five tiers: (a) the original task with the same instruction, which is guarded; (b1, b2) two further LIBERO-Spatial tasks; (c) a LIBERO-Goal task that also places the bowl on the plate; and (d) the LIBERO-Goal control task \emph{turn on the stove}. Tiers b1--d are hidden. \emph{Old-task success} is the mean over tiers a, b1, b2 and c; tier d is reported separately. A second new task, goal-swap task~1 \emph{put the bowl on the stove}, denoted \emph{gs1}, has its own five tiers.

\textbf{LoRA.} We use rank and scale $r=\alpha=32$ on all 130 linear modules of the action expert, namely the attention and MLP projections of its 18 layers, the action input and output projections and the two-layer flow-time MLP. This amounts to 14.1M parameters, or 0.39\% of the policy, with the vision-language backbone frozen. LoRA is trained for 938 steps with batch size 16 and learning rate $10^{-4}$ with cosine decay on 42 scripted demonstrations of the new task with 3{,}087 frames, which takes 35~min on one A100. The guarded statistics use 200 frames of tier~a and 2{,}968 frames of 18 anchor tasks from LIBERO-Object and LIBERO-10, drawn from one half of the base policy's demonstrations; the new-task statistics use 264 samples, or 13{,}200 action tokens, from demonstrations outside the LoRA training set.

\textbf{Evaluation.} Each method is evaluated on 600 held-out episodes: 300 on the new task from 100 unseen layouts with 3 noise seeds each, 100 on tier~a and 50 on each other tier. Held-out layouts are disjoint from the practice pool, and success follows the simulator's predicate; a stricter gripper-release check yields the same conclusions where applied. We report 95\% joint cluster-bootstrap intervals with 10{,}000 resamples over layouts and initial states, pairing methods on the same episodes, and express differences in percentage points (pp). To compare methods at equal learning, the \emph{frontier gain} is the old-task success of a method minus that of the monotone frontier of the 18 non-agent edits on the same held-out set, at the method's new-task success. All analyses were implemented twice independently and agree within $10^{-13}$. Each batch of methods was frozen before its held-out evaluation, with LoRA and the base policy re-run in every batch; headline LoRA numbers come from the first ss0 batch, and the reported forgetting reductions remain within 88--94\% for any batch. Only the LoRA forgetting result was preregistered; all other comparisons are exploratory.

\textbf{Baselines.} We compare against three groups of methods.
\begin{itemize}\setlength{\itemsep}{0pt}\setlength{\parskip}{0pt}\setlength{\topsep}{1pt}
\item \textit{Training-time continual learning}: EWC, O-LoRA-style and InfLoRA-style training adapted to a single new task, each with one hyperparameter selected from three values on the practice pool by a fixed rule~\cite{kirkpatrick2017overcoming,wang2023orthogonal,liang2024inflora}; KL regularization toward the base policy; 20\% replay of old demonstrations; and their combination with $B$ scaled by 0.8, the last three without tuning.
\item \textit{Data-free edits}: scaling the whole update, as in weight interpolation~\cite{yadav2025retain}, and truncating its singular values.
\item \textit{Fixed weight programs}: guard null-space projection; RegMean~\cite{jin2023dataless}; ALTER-N, i.e., AlphaEdit~\cite{fang2025alphaedit} in its published configuration with null-space threshold $10^{-2}$, $\beta=10/n_\mathrm{new}$ and no tuned parameter; and ALTER-R($s$), the ridge program submitted in the session that chose $s=3$, re-run at strength $s$ with $C_\mathrm{g}=\tfrac14C_\mathrm{a}+\tfrac34C_\mathrm{anchor}$, $\mu=10^{-3}\tr(C_\mathrm{g})/d_\mathrm{in}$ and the time-MLP update projected onto the guard null space at 90\% energy. On gs1, $s=1$ was selected by a fixed rule on practice rollouts before any held-out evaluation; on ss0 we report $s=0.3$, selected after a held-out strength sweep and hence optimistic.
\end{itemize}
\textbf{ALTER.} We run four independent sessions with the same brief, each evaluated as submitted and identified by its chosen strength $s$.

\subsection{Learning without forgetting}
\label{sec:main}

\begin{table}[t]
\centering
\caption{Main results on the first new task: held-out success (\%).}
\label{tab:main}
\footnotesize
\setlength{\tabcolsep}{3pt}
\begin{tabular*}{\columnwidth}{@{\extracolsep{\fill}}lccc@{}}
\toprule
& New & Old & Control \\
Method & task & tasks & task \\
\midrule
$\pi_{0.5}$ (no update) & 20.0 & 97.5 & 100 \\
LoRA$^\dagger$ & 72.7 & 24.5 & 83.0 \\
\grouprowfill{4}{Training-time continual learning}
EWC$^\dagger$ & 61.0 & 33.8 & 100 \\
O-LoRA-style$^\dagger$ & 70.5 & 28.1 & 79.0 \\
InfLoRA-style$^\dagger$ & 43.8 & 50.9 & 100 \\
KL regularization$^\dagger$ & 35.7 & 62.6 & 98.0 \\
Replay 20\%$^\dagger$ & 66.7 & 31.0 & 97.0 \\
KL + replay + $0.8B$$^\dagger$ & 38.0 & 92.0 & 100 \\
\grouprowfill{4}{Fixed weight programs}
Guard null-space projection & 35.3 & \textbf{97.8} & 100 \\
RegMean~\cite{jin2023dataless} & 36.7 & 90.2 & 100 \\
ALTER-N (AlphaEdit~\cite{fang2025alphaedit})$^\dagger$ & \textbf{74.8} & 86.4 & 97.0 \\
ALTER-R(0.3)$^{\dagger\S}$ & 71.7 & 81.2 & 100 \\
\grouprowfill{4}{ALTER: four sessions, as submitted}
\textbf{Best session} ($s=0.5$) & 70.7 & 89.2 & 98.0 \\
Mean (range) & 54.3 {\tiny(46.7--70.7)} & 91.4 {\tiny(89.2--93.5)} & 98.5 \\
\bottomrule
\end{tabular*}

\vspace{2pt}
\raggedright\scriptsize New task: ss0, spatial-swap task~0 of LIBERO-PRO. Old tasks: mean of tiers a, b1, b2 and c of Fig.~\ref{fig:setup}; control task: tier d, which shares no motion with ss0. $^\dagger$Mean of two LoRA seeds. $^\S$Strength chosen on this held-out set. Rows span several evaluation batches, with drift of up to 4.5 points. Bold: best, $\pi_{0.5}$ excluded.
\end{table}

Table~\ref{tab:main} and Fig.~\ref{fig:teaser}b show that LoRA learns ss0 but forgets the old tasks, and that none of the training-time methods escapes this trade-off. Under LoRA, Table~\ref{tab:tiers} shows tier~a dropping from 100\% to 8--10\% and tier~c from 96\% to 2--4\% across two evaluation batches. The training-time methods either retain this trade-off or sacrifice most of the learning; the combination of KL, replay and scaling retains 92.0\% old-task success but learns only 18 points above the base policy.

Editing moves the updates toward high new- and old-task success. All four agent sessions restore old-task success to 89--94\% and differ mainly in new-task success, which is governed by the chosen strength; the best session, with $s=0.5$, attains 70.7\% new-task and 89.2\% old-task success. Averaged over the four sessions, new-task success is 54.3\% and old-task success 91.4\%, i.e., more than three times the old-task success of LoRA while keeping about two thirds of its new-task gain. Pooled over the four sessions, the frontier gain is $+28.3$\,pp [$+13.8$, $+34.5$]. It remains positive, at $+23.5$\,pp [$+8.2$, $+32.8$], after a conservative correction for drift between evaluation batches, although individually only the $s=0.5$ session still exceeds the frontier.

\begin{figure}[t]
\centering
\includegraphics[width=\columnwidth]{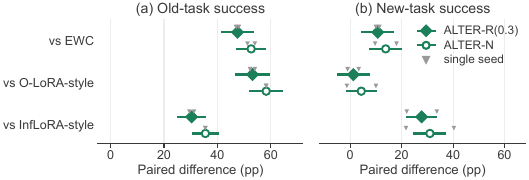}
\caption{Paired held-out differences of the fixed edits minus training-time baselines on the first new task, pooled over two LoRA seeds, with 95\% cluster-bootstrap intervals; triangles show the single-seed estimates. Positive values favor the edit.}
\label{fig:pairs}
\end{figure}

As Fig.~\ref{fig:pairs} shows, ALTER-R(0.3) and ALTER-N outperform EWC-, O-LoRA- and InfLoRA-style training in all six paired comparisons each, covering three baselines and two LoRA seeds. The old-task gains range from $+30.4$ to $+58.2$\,pp, and no new-task difference is significantly negative. Since ALTER-N has no tuned parameter, this conclusion does not depend on the post hoc choice of $s$. ALTER-R also dominates KL regularization and replay, gaining $+50.8$\,pp [$+43.8$, $+57.8$] over replay; only the KL--replay--scaling combination forgets less, by about 9 points in same-batch pairs, at the cost of about 33 points of learning. Same-batch comparisons reveal no advantage of the ridge form over the null-space form.

\begin{table}[t]
\centering
\caption{Held-out success (\%) per old-task tier after learning the first new task.}
\label{tab:tiers}
\footnotesize
\setlength{\tabcolsep}{2.6pt}
\begin{tabular*}{\columnwidth}{@{\extracolsep{\fill}}lcccccc@{}}
\toprule
 & New & a$^\ast$ & b1 & b2 & c$^\ast$ & d \\
 & task & same & other & other & same & \\
Method & ss0 & instr. & spatial & spatial & motion & control \\
\midrule
$\pi_{0.5}$ (no update) & 20.0 & 100 & 96 & 98 & 96 & 100 \\
LoRA & \textbf{74.3} & 10 & 38 & 48 & 4 & 86 \\
\grouprowfill{7}{Training-time continual learning}
EWC & 62.0 & 11 & 74 & 48 & 8 & \textbf{100} \\
O-LoRA-style & 73.0 & 5 & 40 & 62 & 6 & 84 \\
InfLoRA-style & 50.0 & 16 & 96 & 82 & 10 & \textbf{100} \\
KL regularization & 36.7 & 71 & 62 & 52 & 76 & 98 \\
Replay 20\% & 66.3 & 14 & 68 & 48 & 0 & 98 \\
KL + replay + $0.8B$ & 39.3 & 91 & 94 & 90 & 94 & \textbf{100} \\
\grouprowfill{7}{Weight programs}
Guard null-space projection & 35.3 & \textbf{99} & 96 & \textbf{100} & \textbf{96} & \textbf{100} \\
ALTER-N & 71.7 & 74 & 94 & 96 & 82 & 98 \\
ALTER-R(0.3) & 72.0 & 77 & 96 & 88 & 68 & \textbf{100} \\
\textbf{ALTER} ($s=0.5$) & 70.7 & 87 & \textbf{98} & 94 & 78 & 98 \\
\bottomrule
\end{tabular*}

\vspace{2pt}
\raggedright\scriptsize Tiers as in Fig.~\ref{fig:setup}; a is guarded, b1--d are hidden. $^\ast$Shares the new task's motion. Tier a: 100 episodes, others: 50. Bold: best, $\pi_{0.5}$ excluded.
\end{table}

Table~\ref{tab:tiers} shows that forgetting concentrates where the tasks overlap. EWC-, O-LoRA- and InfLoRA-style training and replay partially protect tiers b1, b2 and d but not tiers a and c, which share the new task's motion and remain at 0--16\%; only the KL-based variants retain a and c, at the cost of learning. Weight programs recover both tiers: the $s=0.5$ session reaches 87\% on the guarded tier~a, whose practice episodes it used, and 78\% on the hidden tier~c, which no part of the procedure observed. Some forgetting remains on these two tiers.

The contrast has a simple explanation. A training-time constraint must choose the directions to protect before the update exists; under task conflict, the directions that the new task needs overlap with those of tiers a and c, so a constraint strong enough to protect them also blocks learning. The edit acts on a finished update and attenuates each input direction by its measured ratio of old-task to new-task energy, as in Fig.~\ref{fig:principle}b, keeping the shared directions that carry the new skill.

\subsection{Other tasks, seeds, held-out sets and task sequences}
\label{sec:general}

\begin{figure*}[t]
\centering
\includegraphics[width=\textwidth]{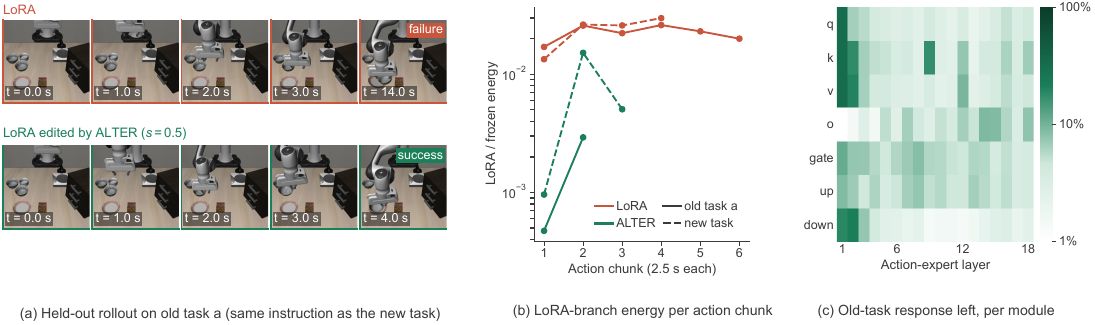}
\caption{Edited policy on held-out episodes. (a)~Old task~a: LoRA fails, the edit succeeds. (b)~LoRA-branch energy per action chunk. (c)~Response left on guarded inputs, per module.}
\label{fig:case_rollout}
\end{figure*}

\begin{table}[t]
\centering
\caption{Other settings and a two-task sequence: held-out success (\%).}
\label{tab:more}
\footnotesize
\setlength{\tabcolsep}{2pt}
\begin{tabular*}{\columnwidth}{@{\extracolsep{\fill}}lcccccc@{}}
\toprule
\grouprowfill{7}{(a) Second held-out set, second LoRA seed and second new task}
 & \multicolumn{2}{c}{LoRA} & \multicolumn{2}{c}{ALTER-R(1)} & \multicolumn{2}{c}{ALTER-N} \\
\cmidrule(lr){2-3}\cmidrule(lr){4-5}\cmidrule(l){6-7}
Task, setting & New & Old & New & Old & New & Old \\
\midrule
ss0, held-out set 1 & \textbf{73.7} & 26.0 & 62.7 & \textbf{88.8} & 73.3 & 85.2 \\
ss0, held-out set 2 & \textbf{74.0} & 19.5 & 62.0 & \textbf{87.8} & \nap & \nap \\
ss0, LoRA seed 2 & 71.7 & 23.0 & 64.0 & 85.8 & \textbf{77.3} & \textbf{86.5} \\
gs1, held-out set 1 & 25.3 & 34.8 & \textbf{44.3} & \textbf{91.8} & \nap & \nap \\
gs1, held-out set 2 & 33.7 & 33.8 & 55.7 & 93.2 & \textbf{63.3} & \textbf{96.0} \\
\grouprowfill{7}{(b) Sequence: learn ss0, then gs1; mean of two seeds}
Edited after & \multicolumn{2}{c}{ss0} & \multicolumn{2}{c}{gs1} & \multicolumn{2}{c}{Original tasks, $\Delta$} \\
\midrule
no step, LoRA only & \multicolumn{2}{c}{1.5} & \multicolumn{2}{c}{\textbf{34.3}} & \multicolumn{2}{c}{$-76.5$} \\
step 2 only & \multicolumn{2}{c}{68.3} & \multicolumn{2}{c}{30.7} & \multicolumn{2}{c}{$-53.5$} \\
step 1 only & \multicolumn{2}{c}{5.3} & \multicolumn{2}{c}{33.8} & \multicolumn{2}{c}{$-79.1$} \\
both steps, ALTER-R & \multicolumn{2}{c}{70.2} & \multicolumn{2}{c}{28.0} & \multicolumn{2}{c}{$\mathbf{-9.0}$} \\
both steps, ALTER-N & \multicolumn{2}{c}{\textbf{74.7}} & \multicolumn{2}{c}{12.3} & \multicolumn{2}{c}{$-10.9$} \\
\bottomrule
\end{tabular*}

\vspace{2pt}
\raggedright\scriptsize
gs1: goal-swap task~1 of LIBERO-PRO, with its own old-task tiers. (a) Held-out sets 1 and 2 use disjoint layouts. Base policy, new/old, in row order: 20.0/97.5, 23.7/98.0, 20.0/97.5, 8.3/97.2, 14.7/97.5; \nap: not run. (b) Base policy: 20.0 on ss0, 8.3 on gs1. $\Delta$: change on the eight original old tasks vs.\ $\pi_{0.5}$. ALTER-R uses $s=0.3$, then $s=1$. Bold: best per row in (a), per column in (b).
\end{table}

\textbf{Tasks, seeds and held-out sets.} Table~\ref{tab:more}a shows that the effect holds beyond the setting in which it was developed. Across a second ss0 held-out set, a second LoRA seed and two held-out sets of gs1, LoRA retains 19.5--34.8\% old-task success, whereas the edited updates retain 85.2--96.0\%. On gs1, where LoRA reaches only 25--34\% new-task success, the edited updates even learn more than LoRA. There, the strength of ALTER-R was selected on practice rollouts before the held-out evaluation, and its frontier gain over the base, LoRA and the null-space projection is $+57.0$\,pp [$+48.3$, $+63.3$].

\textbf{Task sequences.} Table~\ref{tab:more}b reports learning ss0 and then gs1 with two seeds, on 1{,}125 held-out episodes per method because the two held-out sets share 75. With LoRA alone, the second task erases the first, whose success falls to 1.5\%, and the original tasks lose 76.5 points. Editing after every task maintains the first task at 70.2\% and limits the loss on the original tasks to 9.0 points, at a cost of $-6.3$\,pp [$-12.2$, $-0.5$] on task~2, which misses our preset non-inferiority margin of $-10$\,pp. A single edit is insufficient: editing only after the last task cannot undo the forgetting caused by the first update, and editing only after the first task is undone by the subsequent fine-tuning. ALTER-N barely learns the second task in sequence, reaching only 12.3\%, for reasons we have not identified.

\subsection{Ablations and analysis}
\label{sec:ablation}

\begin{table}[t]
\centering
\caption{Ablations on ss0 (held-out success, \%).}
\label{tab:ablation}
\footnotesize
\setlength{\tabcolsep}{4pt}
\begin{tabular*}{\columnwidth}{@{\extracolsep{\fill}}lcc@{}}
\toprule
Variant & New & Old \\
\midrule
\grouprowfill{3}{Ridge program}
time MLP excluded, large $\mu$ & \textbf{73.0} & 78.8 \\
time MLP in ridge, large $\mu$ & 69.7 & 81.2 \\
time MLP excluded, small $\mu$ & 71.7 & 80.2 \\
time MLP in ridge, small $\mu$ & 56.3 & 56.0 \\
strength $s=0.3$ & 71.7 & 83.2 \\
strength $s=1$ & 62.7 & 88.8 \\
strength $s=10$ & 38.0 & \textbf{94.5} \\
\grouprowfill{3}{Data-free edit}
scale update by 0.5 & 26.0 & 70.2 \\
scale update by 0.75 & 50.7 & 38.0 \\
truncate to rank 2 & \textbf{74.7} & 23.0 \\
\bottomrule
\end{tabular*}

\vspace{2pt}
\raggedright\scriptsize
Single runs, three batches. Large $\mu$: $10^{-3}\tr(C_\mathrm{g})/d_\mathrm{in}$; small $\mu$: $10^{-6}\tr(C_\mathrm{n}{+}sC_\mathrm{g})/d_\mathrm{in}$. Bold: best per column.
\end{table}

Table~\ref{tab:ablation} shows that data-free edits are ineffective: scaling trades learning for retention along an unfavorable curve, and rank-2 truncation retains all of the forgetting. Within the ridge program, the treatment of the flow-time MLP determines the outcome. With neither remedy, that is, without excluding the time MLP from the ridge map or using a larger $\mu$, the edit collapses to 56.3\% new-task and 56.0\% old-task success, whereas either remedy alone yields 69.7--71.7\% and 80.2--81.2\%; the interaction of the two factors on the frontier gain is $-49.7$\,pp [$-71.6$, $-32.0$]. Per-module statistics do not predict this effect: the two small-$\mu$ variants have nearly identical layer-wise surrogate losses but differ by 54 points in frontier gain, because the failure arises only at flow times outside the sampled span. Increasing $s$ moves monotonically along the trade-off of Proposition~\ref{prop:monotone}, from 71.7/83.2 at $s=0.3$ to 38.0/94.5 at $s=10$.

Fig.~\ref{fig:case_rollout} analyzes the edited policy of the $s=0.5$ session. Its update retains 98.2\% of its response on new-task inputs and only 5.0\% on guarded inputs, with the suppression spread over all layers; the time-MLP update is removed. The same pattern appears in closed loop. With forward hooks on every LoRA layer, on six held-out old-task episodes, selected as cases where LoRA fails and the edited policy succeeds, the edited branch remains 4--41 times weaker than that of LoRA in every forward pass, while on the new task it reaches 58--74\% of the LoRA level in the second action chunk. In weight space, the edit increases the norm of the update by a factor of 100--360 in low-energy input directions, which may explain the residual forgetting on hidden tiers.

\subsection{Inside the agent sessions}
\label{sec:sessions}

\begin{table}[t]
\centering
\caption{Resource use per agent session.}
\label{tab:cost}
\footnotesize
\begin{tabular*}{\columnwidth}{@{\extracolsep{\fill}}lcc@{}}
\toprule
Per session & Mean & Range \\
\midrule
Tool calls & 14.0 & 12--16 \\
\quad kernel / probe / rollout & 5.8 / 1.8 / 5.0 & 5--6 / 1--2 / 4--6 \\
Wall time (h) & 0.56 & 0.41--0.97 \\
Visible output tokens (k) & 3.0 & 2.6--3.2 \\
Cumulative input tokens (k) & 300 & 216--365 \\
\bottomrule
\end{tabular*}

\vspace{2pt}
\raggedright\scriptsize
All sessions used the full budget of 200 practice episodes. Tokens are estimated as characters/4 of the visible output and cumulative visible context, assuming one model call per tool call.
\end{table}

\begin{figure}[t]
\centering
\includegraphics[width=\casestudywidth]{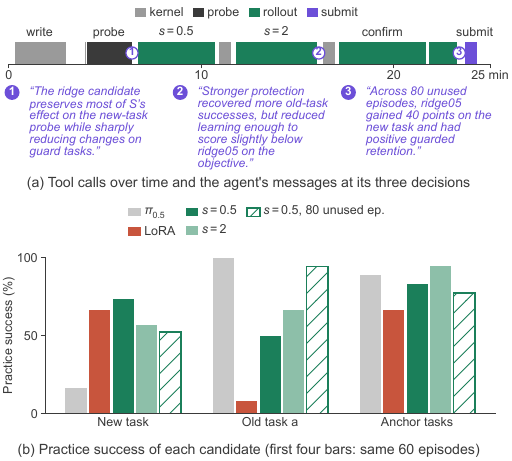}
\caption{Case study of the $s=0.5$ session; ridge05 denotes its $s=0.5$ candidate.}
\label{fig:case_session}
\end{figure}

Table~\ref{tab:cost} shows that each session produced a verified program in under an hour, using 12--16 tool calls, most of the time in rollouts, and 2.6--3.2k tokens of visible output. Each session used 4--6 rollout calls and 1--2 probes. Recording the statistics takes under three GPU minutes, and editing all 130 modules takes 36~s on eight CPU threads. By contrast, each training-time baseline requires a new GPU run of 938--1{,}185 steps, or 35--80~min, per hyperparameter setting and seed, whereas a submitted program reruns in under a minute on a CPU.

\textbf{Case study.} Fig.~\ref{fig:case_session} traces the session that chose $s=0.5$. The agent wrote two candidates, a guard null-space projection and the ridge map, and, as message~1 shows, probed the latter on fixed frames. On 60 practice episodes, $s=0.5$ succeeded in 22 of 30 new-task episodes but in only 6 of 12 tier-a episodes; $s=2$ raised tier~a to 8 of 12 at the cost of five new-task successes, and in message~2 the agent retained $s=0.5$ because it scored higher on the stated objective. In message~3 it confirmed this choice on 80 unused episodes, with 21/40 new-task successes against 32/40 for LoRA and 5/40 for the base policy, and 17/18 on tier~a against 0/18 and 17/18; it then verified the bit-identical rebuild and submitted. On the held-out set, which it never observed, the program reached 70.7\% new-task and 89.2\% old-task success.

All four sessions followed this pattern, and every first submission was accepted. Since the brief named the ridge form, the agent contributed a working instantiation and a strength chosen from closed-loop evidence. Three sessions chose conservative strengths of 3--4 and learned less than the $s=0.5$ session. A mechanical rule that selects $s$ from the same paired practice rollouts performs about as well. On ss0, it selects $s=3$, the strength submitted in one session, with a post hoc frontier gain of $+19.4$\,pp, within the range of $+15.8$ to $+57.5$\,pp of the four sessions, whose pooled gain is $+28.3$\,pp. On gs1, where no session was run, it selects $s=1$ before any held-out evaluation and gains $+57.0$\,pp [$+48.3$, $+63.3$] over a smaller frontier that is not comparable to ss0. The agent therefore does not find better edits than a simple rule. In a pilot with a stricter learning constraint, it submitted an almost unchanged update with 73.7\% new-task and 24.0\% old-task success, indicating that the stated objective determines what the agent writes.

\section{Conclusion}
\label{sec:conclusion}

We presented ALTER, a learn-then-edit method and, to our knowledge, the first study of weight-space programming for continual learning of a VLA manipulation policy. Gradient-based LoRA fine-tuning acquires the new task; an LLM agent then edits the low-rank update with a short, closed-form program that it tests on practice rollouts and that is re-executed bit-identically before deployment. On $\pi_{0.5}$ and LIBERO-PRO, the edited updates reduced forgetting by 88--94\% while keeping most of the new-task gain, outperformed training-time continual learning baselines, and remained effective across tasks, seeds, held-out sets and a two-task sequence. Because the edit is an explicit program over the adapter, it needs no retraining, preserves the adapter format, and can be audited line by line. More broadly, the results suggest that editing a trained adapter after the fact, guided by measured input statistics, can complement training-time continual learning rather than replace it.

Three directions follow. First, the evaluation should extend to physical robots, further base policies and longer task streams, under deployment-anchored protocols such as those developed for driving planners~\cite{li2026continualdrive}. Second, the agent could be given a larger operator space than the ridge form named in its brief, so that it discovers edits rather than instantiating one. Third, because the edit applies to any trained adapter, it could be stacked on training-time methods such as KL regularization or replay, and coupled with deployment data such as human takeovers~\cite{li2026failpointx,ren2026improving} and with agentic orchestration of the wider autonomy stack~\cite{huang2026rosedrive,huang2026agentmot}.

\bibliographystyle{IEEEtran}
\bibliography{IEEEabrv,references}

\end{document}